\documentclass{article}

\usepackage[preprint]{cpal_2027}

\usepackage{amsmath,amssymb,amsfonts}
\usepackage{booktabs}
\usepackage{graphicx}
\usepackage{url}
\usepackage[hidelinks]{hyperref}
\usepackage{microtype}
\newtheorem{ocresult}{Theorem}
\newsavebox{\ocTableBox}
\newenvironment{adjusttable}{\begin{lrbox}{\ocTableBox}}{%
  \end{lrbox}%
  \ifdim\wd\ocTableBox>\linewidth
    \resizebox{\linewidth}{!}{\usebox{\ocTableBox}}%
  \else
    \usebox{\ocTableBox}%
  \fi}

\title{Learning Which Geometric Freedoms to Release:\\
Observation-Conditioned Parsimony for Few-Shot\\
Homography and RPC Estimation}

\author{%
  \textbf{Haolong HUANG}$^{1}$ \qquad
  \textbf{Qiyan LUO}$^{1}$ \qquad
  \textbf{Yingdong PI}$^{1}$ \qquad
  \textbf{Mi WANG}$^{1}$\thanks{Corresponding author: \texttt{miwang@whu.edu}}\\[4pt]
  $^{1}$Wuhan University, Wuhan, China \qquad
  \texttt{\{haolong.huang,luoqy26,pyd\_imars\}@whu.edu}, \quad
}

\begin{document}

\maketitle

\begin{abstract}
How much geometry can a few correspondences reliably constrain? We use source scenes to learn which model orders predict well beyond the observed region and how much individual coefficients typically vary. In a controlled six-point HPatches experiment, layout-conditioned selection reduces query RMSE by $0.477$ normalized pixels over BIC at equal mean complexity. On unseen MegaDepth-X facades with four matches in a $15\%$ window, selecting among similarity, affine, and projective maps cuts RMSE from $56.239$ to $24.494$ normalized pixels relative to a fixed projective fit. For satellite rational polynomial cameras (RPCs), we transfer one prior per direction across cities, rescaling coefficient penalties by observed spans. Sparse updates achieve $0.404$ and $0.378$ pixels across eight scales in Jacksonville and Omaha. Grouping high-order penalties increases RMSE by $0.055$ and $0.107$ pixels even after retuning. The key is to learn what a new scene cannot easily reveal from a few points: the extrapolation risk of each model or the relative cost of changing each coefficient. The observations then determine which freedoms to use.
\end{abstract}

\section{Introduction}
\label{sec:intro}

\begin{figure}[t]
\centering
\includegraphics[width=0.92\textwidth]{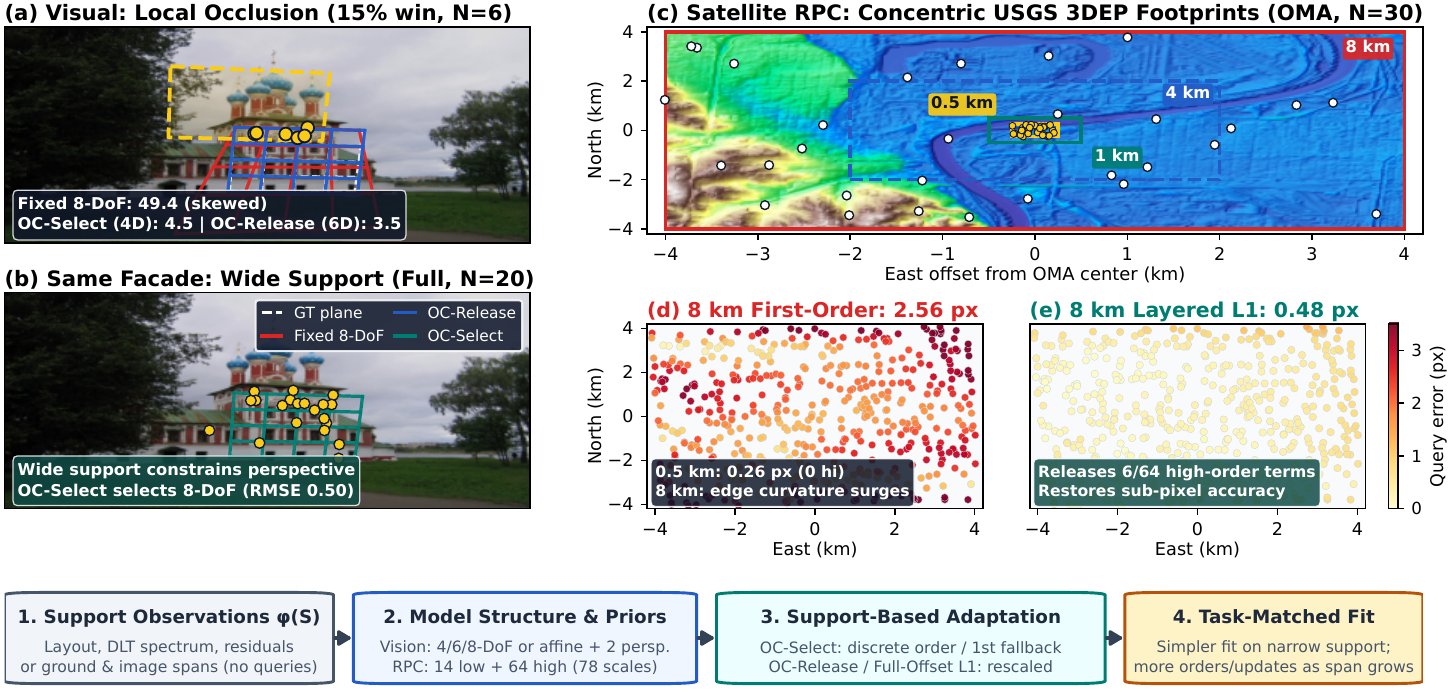}
\caption{\textbf{Model order on a facade and coefficient updates over terrain.} \emph{Left (unseen MegaDepth-X):} (a) In a $15\%$ window ($N{=}6$), fixed $8$-DoF extrapolates poorly ($49.4$ norm.\ px), whereas OC-Select ($4$-DoF, $4.5$) and OC-Release (zero perspective offsets, $6$-DoF, $3.5$) preserve the facade; (b) wide support ($N{=}20$) selects $8$-DoF ($0.50$). \emph{Right (OMA 3DEP, $N{=}30$):} (c--e) First-order suffices at $0.5$\,km ($0.26$\,px) but degrades at $8$\,km ($2.56$\,px), where layered $\ell_1$ updates $6/64$ terms ($0.48$\,px). \emph{Bottom:} Support-conditioned adaptation; Full-Offset $\ell_1$ regularizes the low-order RPC block as well.}
\label{fig:teaser}
\end{figure}

Six points spread across a facade can constrain perspective that six points clustered in a corner cannot; thirty ground control points on a small patch may require only a first-order camera model, yet the same budget spread across several kilometers can expose marked polynomial curvature (Fig.~\ref{fig:teaser}). Both settings ask how much of a geometric mapping the observations justify estimating~\cite{ma2022principles,torr1998geometric,tao2001comprehensive}. Our organizing principle is that \emph{the useful complexity of a geometric fit depends on where its observations lie}. Vision and satellite recovery probe complementary facets of this principle: shrinking visual support while holding the image query region fixed makes extrapolation harder, whereas expanding a satellite footprint enlarges the domain of both fitting and prediction, increasing low-order approximation bias.

Small residuals can conceal poor extrapolation, and coefficient magnitudes depend on units. Which information can we learn once and reuse to find a simpler fit as observation geometry changes? We study two complementary answers (Table~\ref{tab:duality}). For homographies, \textbf{OC-Select} predicts relative query errors for $4/6/8$-DoF fits, while \textbf{OC-Release} learns centers and scales for two perspective offsets above a free affine base. For RPCs, \textbf{Full-Offset $\ell_1$} learns these statistics for all $78$ coefficients and rescales them using observed spans.

\paragraph{Contributions.}
(i)~We characterize gains from allocating complexity at fixed mean dimension and test learned order selection on paired HPatches layouts and real matches.
(ii)~We prove invariance of standardized updates under diagonal rescaling and test RPC prior transfer across three cities without scale labels.
(iii)~We show that pooling scales increases cross-dataset and cross-city errors even after retuning and identify regimes where quadratic shrinkage remains competitive.

\section{Related Work}
\label{sec:related}

\paragraph{Geometric model selection and robust estimation.}
Classical criteria such as GRIC~\cite{torr1998geometric} and Geometric AIC~\cite{kanatani1998geometric} trade residuals against DoF, while DEGENSAC~\cite{chum2005two} and QDEGSAC~\cite{frahm2006ransac} handle planar degeneracies in epipolar estimation. Modern consensus methods---GC-RANSAC~\cite{barath2018graph}, MAGSAC~\cite{barath2019magsac}, and MAGSAC++~\cite{barath2020magsac++}---improve inlier recovery, and deep networks regress fixed $8$-DoF maps~\cite{cao2022iterative}. We complement robust consensus by retaining \texttt{USAC\_MAGSAC} for inliers and adapting $\{4,6,8\}$-DoF complexity to support geometry.

\paragraph{Few-shot RPC modeling and regularization.}
Rational Function Models (RFMs) parameterize satellite cameras~\cite{tao2001comprehensive}. Under scarce control, prior work applies image-space bias compensation~\cite{grodecki2003block,fraser2005bias,shen2017rpc} or regularizes single-scene fits via Tikhonov damping~\cite{tao2001comprehensive}, L1LS~\cite{long2015l1ls}, PCA variants~\cite{naeini2020pca,gholinejad2020apca,yan2024aspca}, robust penalties~\cite{akiki2021robust}, positive denominators~\cite{chok2023positive}, or low-rank completion~\cite{hu2026lrmc}. Building on coordinate conditioning~\cite{hartley1997defense} and noisy-design sparsity~\cite{rosenbaum2010sparse,zhu2011sparsity,loh2012high}, we link physical span to useful RPC complexity and transfer per-term scales across footprints via monomial rescaling.

\paragraph{Parsimony and meta-learned priors.}
Meta-regularization lowers few-shot complexity~\cite{tipping2001sparse,denevi2019learning,khodak2019adaptive,kang2023meta}, typically via Euclidean $\ell_2$ shrinkage~\cite{denevi2019learning,khodak2019adaptive}, fixed sparse supports~\cite{wang2021sample}, or dynamic sparse and low-rank decompositions~\cite{yildirim2024continual,makni2025unified}. Jia et al.~\cite{jia2026weak} show that mismatched diffusion priors still aid reconstruction when measurements are informative and local structure is shared, though large contiguous gaps limit transfer. We ask a complementary geometric question: given a source prior, which parameters do target observations constrain well enough to improve out-of-support prediction?

\section{Observation-Conditioned Model Selection and Sparse Adaptation}
\label{sec:method}

Each task supplies $N$ noisy support correspondences $\mathcal S=\{(x_i,y_i)\}$ and an independent query set $\mathcal Q$ for evaluation (image-to-image in vision; longitude, latitude, height to image pixels in RPC recovery). Given a model hierarchy, the target fit selects a model dimension or updates a subset $\mathcal A(\mathcal S)=\{j:\hat z_j\ne0\}$ of standardized offsets (Table~\ref{tab:duality}). Unchanged offsets retain their source values and still contribute to prediction; update counts measure adaptation in this basis rather than statistical degrees of freedom. Proofs appear in Appendix~\ref{app:parsimony}.

\begin{table}[t]
\centering
\caption{How model structure shapes adaptation. Both domains cap per-task RMSE at $100$ (cap100).}
\label{tab:duality}
\scriptsize
\setlength{\tabcolsep}{4pt}
\begin{tabular}{@{}p{1.12in}p{2.25in}p{2.38in}@{}}
\toprule
Dimension & Visual Homography & Satellite RPC Recovery \\
\midrule
Model hierarchy & Similarity, affine, projective ($4/6/8$-DoF) & $14$ low-order plus $64$ higher-order rational terms \\
Main decision & Select order or adjust $2$ perspective offsets & Adapt a sparse subset of all $78$ standardized offsets \\
Source learning & Order predictor and perspective prior & Per-coefficient centers $\mu$ and scales $s$ \\
Support information & Layout, conditioning, and fit residuals & Ground and image spans for coordinate rescaling \\
Complexity & Selected dimension or $6+\|z_{\mathrm{high}}\|_0$ & High-order updates ($+$ 1st-order rate for OC-Select) \\
Error units & Normalized image pixels (norm.\ px) & Image pixels (px) \\
\bottomrule
\end{tabular}
\end{table}

\subsection{When does allocating complexity by task help?}
\label{sec:allocation}
Suppose a budget fits a larger model on a fraction $p$ of tasks using deployment support features $X$. Let $D$ be the smaller fit's query loss minus the larger fit's loss (including any clipping), and $g(X)=\mathbb E[D\mid X]$.

\begin{ocresult}[Equal average complexity]\label{thm:allocation}
For two models of fixed dimensions and integrable losses, let $a(X)\in[0,1]$ be the probability of choosing the larger model, with $\mathbb E a=p$, $0<p<1$. Compared with an independent choice of probability $p$, the reduction in expected loss is
\[
 R_{\rm independent}-R_a=\operatorname{Cov}(a(X),g(X)).
\]
The optimal rule assigns the larger model to the upper $p$ fraction of conditional gains, randomizing at ties. Its gain is strictly positive exactly when $g(X)$ is not almost surely constant.
\end{ocresult}
Policies with identical mean complexity can thus differ in risk whenever $X$ predicts where flexibility helps; our visual equal-budget BIC and layout-mismatch tests probe this across three orders.

\subsection{Why can the preferred order change?}
\label{sec:geometry_gain}
Consider two nested least-squares fits on one task. Subtracting a reference, let support and query means be $B\alpha+H\delta$ and $B_Q\alpha+H_Q\delta$, with $\delta=0$ in the smaller fit. Writing $C=B^\dagger H$, $U=H-BC$, $G=H_Q-B_QC$, and $T=G^\top G/|\mathcal Q|$, $G$ measures what the support-fitted base misses on $\mathcal Q$.

\begin{ocresult}[Benefit of additional coordinates]\label{thm:benefit}
For fixed designs, full column rank of $[B,H]$ and zero-mean support noise with covariance $\sigma^2 I$, the expected reduction in squared error per query point is
\[
 R_{\rm small}-R_{\rm large}
 =\delta^\top T\delta-\sigma^2\operatorname{tr}\!\left[T(U^\top U)^{-1}\right].
\]
For one additional column $u$ with $T>0$, fitting it helps exactly when $|\delta|\,\|u\|_2>\sigma$.
\end{ocresult}
A parameter critical on $\mathcal Q$ can still hurt when estimated from clustered support: near an affine map, halving support radius shrinks the residualized perspective column norm by four (Appendix~\ref{app:parsimony}), though large $|\delta|$ can still justify release. Theorem~\ref{thm:benefit} averages over noise at fixed truth locally; neither $\delta$ nor $\mathcal Q$ enters deployment, and no inverse-Gram formula is applied to underdetermined RPCs.

\subsection{Selecting among nested models with OC-Select}
\label{sec:method_oc_select}

Given nested candidates $\mathcal{M}_1 \subset \dots \subset \mathcal{M}_M$, a source-trained ridge regressor maps support features $\phi(\mathcal{S})$ to predicted query errors. For homography ($k\in\{4,6,8\}$-DoF via Hartley-normalized DLT with support and query RMSE $r_k,e_k$), $\phi(\mathcal{S})\in\mathbb{R}^7$ stacks $\log N$, $\log(\text{hull fraction})$, $\log(\sigma_{\min}/\sqrt{2N})$, $\log(\sigma_{\min}/\sigma_{\max})$ of the normalized DLT matrix, and $\{\log(1+r_k)\}$. Group-balanced ridge ($\alpha{=}10$) predicts $\log(e_k/e_8)$ and selects the simplest order within $1.05\times$ of minimum predicted error. For RPC deployment without scale labels (comparing first-order vs.\ layered third-order), $\phi(\mathcal S)\in\mathbb R^4$ uses $\log_{10}\max(W,1)$ (max UTM distance in m), $\log_{10}\max(s_z,0.1)$ (height std in m), $\log(1+r_{\mathrm{first}})$, and $\log_{10}\kappa_2$ (normalized degree-$2$ condition number); standardized source ridge regressions predict $\log(1+e_k)$ from inner date-held-out cap100 errors, and we pick the simplest candidate within $+0.05$\,px of the clipped $[0,100]$\,px minimum (four-tier diagnostic variant in Appendix~\ref{app:scale_and_data}).

\paragraph{Checking a selected visual model.}
Coverage fallback forces $8$-DoF below the source $5$th percentile of hull area or $\sigma_{\min}$, inflating variance where Theorem~\ref{thm:benefit} favors simplification. Our support-inadequacy check instead tests excess bias on $\mathcal S$: for $k\in\{4,6\}$, using source tasks where simplification is safe ($e_k\le e_8+0.5$ and $e_8\le3\Rightarrow e_k\le3$ norm.\ px), we compute group-weighted $90$th percentiles of $r_k-r_8$ and $r_k/\max(r_8,0.5)$. At deployment, a predicted $k<8$ is accepted if neither statistic exceeds its threshold; otherwise we step up (re-checking $k{=}6$ after $k{=}4$) and use $8$-DoF if no lower order passes.

\subsection{Sparse updates for perspective and RPC coefficients}
\label{sec:method_oc_release}

Partitioning parameters into free coordinates $F$ and penalized coordinates $P$ with group-balanced source centers $\mu$ and scales $s$ (standard deviations when centered; RMS magnitudes when $\mu{=}0$) and $\theta_P=\mu_P+s_P\odot z_P$, we solve
\begin{equation}
\label{eq:sparse_release}
\min_{\theta_F,\, z_P}
\ \mathcal{L}_{\mathrm{obs}}\!\big(\theta_F,\, \mu_P+s_P\odot z_P;\, \mathcal{S}\big)
\;+\; \beta \|z_P\|_1.
\end{equation}
In vision, $F$ holds six affine terms and $P$ the two perspective terms $p=(h_7,h_8)^\top$. Centering each image and scaling by half its longer side ($b$ on the target, with pixel diagonal $D$) gives normalized points $u_i,v_i$, $\tilde u_i=(u_i^\top,1)^\top$, and $\mathcal L_{\mathrm{obs}}(A,p)=\frac{(1000b/D)^2}{N}\sum_{i=1}^N\|A\tilde u_i/(1+u_i^\top p)-v_i\|_2^2$. Least squares profiles out $A\in\mathbb R^{2\times3}$ for fixed $p$; enforcing $1+u_c^\top p\ge0.05$ at the four corners of the $25\%$-padded, image-clipped support box ensures local positivity, solved via variable splitting with $\beta\in\{0.01,0.03,0.1,0.3,1,3,10\}$ tuned by five-fold source-group CV. For RPC deployment, \textbf{Full-Offset $\ell_1$} sets $P=\{1,\ldots,78\}$ and $F=\varnothing$ (regularizing low-order terms on small patches as well), minimizing $\mathcal L_{\mathrm{obs}}=\sum_i\|f_\theta(x_i)-y_i\|_2^2/\sigma_{\mathrm{px}}^2$ ($\sigma_{\mathrm{px}}{=}0.5$\,px) via nonnegative splitting, L-BFGS-B, and scaled KKT checks. Comparators include layered $\ell_1$ ($14$ free, $64$ penalized), zero-centered source-scale $\ell_1$ ($78$ RMS-scaled), isotropic baselines ($s_j{=}1$), and scale-scan $14$/$38$-term RMS fits ($\beta{=}1$). Solver failures or sampled query denominator sign changes receive the $100$ cap.

\subsection{Invariance of standardized updates under diagonal rescaling}
\label{sec:method_rescaling}

A penalized coordinate carries unit-change cost $\beta/s_j$. With $S=\operatorname{diag}(s)$, free parameters $b$, and physical observation loss $\ell$, changing units should preserve which updates are worthwhile.

\begin{ocresult}[Transfer of sparse updates]\label{thm:transfer}
Suppose $\theta' = D\theta$ on the penalized block for a positive diagonal $D$. The unique center and positive diagonal scale preserving every standardized offset are $\mu'=D\mu$ and $S'=DS$. If the feasible sets correspond bijectively and the physical loss and $\beta$ are unchanged, the sets of optimal standardized updates, hence their possible active sets, coincide. For the objective $\ell(b,\mu+Sz)+\beta\|z\|_1$ with $\beta>0$, differentiable convex $\ell$, unconstrained variables and $b_0$ minimizing $\ell(b,\mu)$, zero update is optimal precisely when
\[
 \|S\nabla_{\theta}\ell(b_0,\mu)\|_\infty\le\beta .
\]
This test is invariant under the same change of units.
\end{ocresult}
Theorem~\ref{thm:transfer} establishes coordinate equivalence for a fixed problem (the gradient test remaining necessary at an interior zero-offset optimum for nonlinear cameras); cross-city transferability of $s$ is tested empirically. For an RPC monomial $L^{a_j}P^{b_j}H^{c_j}$ ($a_j{+}b_j{+}c_j\le3$) with target-to-source East, North, and Height half-span ratios $(r_L,r_P,r_H)$ and fixed origins, coordinate substitution yields $D_{jj}=\gamma_j$:
\begin{equation}
\label{eq:monomial_cov}
\gamma_j \;=\; r_L^{a_j}\, r_P^{b_j}\, r_H^{c_j} \cdot \left(\frac{s_{\mathrm{img}}^{\mathrm{src}}}{s_{\mathrm{img}}^{\mathrm{tgt}}}\right)^{\mathbb{I}[j \in \text{numerator}]},
\end{equation}
using matching row/column image half-scales. At deployment we estimate spans solely from $\mathcal S$ and set $\mu'_j=\gamma_j\mu_j$, $s'_j=\max(\gamma_js_j,10^{-12})$ (origin shifts and the $10^{-12}$ floor are approximate).

\section{Homography Estimation under Limited Support}
\label{sec:visual}

\paragraph{Datasets and protocol.}
We test three benchmarks: (D1)~\textbf{HPatches viewpoint}~\cite{balntas2017hpatches} ($51$ sequences, $5$-fold hold-out; $92$ real-SIFT pairs / $5{,}220$ tasks for occlusion and transfer); (D2)~\textbf{MegaDepth-X facades}~\cite{li2026megadepthx} ($29$ landmarks, $289$ pairs, $15{,}340$ tasks, strictly split into $15$ train and $14$ unseen test landmarks with $134$ pairs / $7{,}085$ tasks on depth-verified vertical planes); and (D3)~\textbf{EVD}~\cite{mishkin2015mods} ($12$ deduplicated OOD pairs, $85$ tasks, $N{=}6$). We report group-macro forward query RMSE normalized by $1{,}000/\text{target diagonal}$ and capped at $100$ (norm.\ px, $4{,}000$ group-bootstrap $95\%$ paired CIs) against fixed $4/6/8$-DoF, GRIC~\cite{torr1998geometric}, test-matched equal-budget BIC, \textbf{Support LOOCV} ($\{4,6,8\}$-DoF; exact $N\le12$, $12$-fold $N\ge20$, $\{4,6\}$ at $N{=}4$), and perspective $\ell_2$.

\subsection{Controlled paired layout intervention}
\label{sec:vis_layout}

\begin{figure}[t]
\centering
\includegraphics[width=\textwidth]{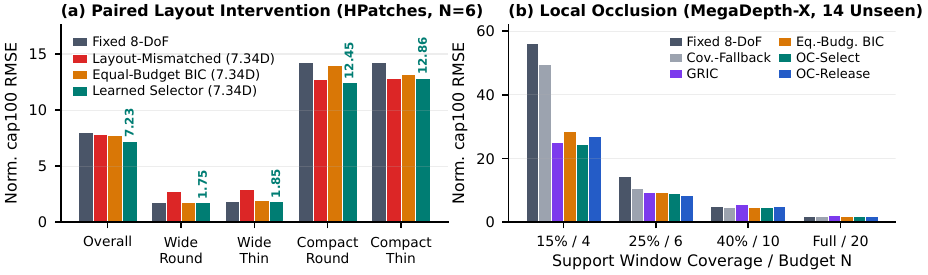}
\caption{\textbf{Observation geometry governs visual parsimony.} (a) Paired HPatches layout intervention ($N{=}6$, equal $7.344$ mean DoF). (b) Local occlusion scan across $14$ unseen MegaDepth-X landmarks.}
\label{fig:vis_layout_local}
\end{figure}

To isolate layout at fixed $N{=}6$, we form $612$ paired blocks across $51$ HPatches sequences ($102$ pairs, $2{,}448$ tasks), fixing the image pair, ground-truth homography, $0.5$\,px noise, and $529$ queries while varying coverage (wide vs.\ $0.35\times$ compact) and aspect ratio ($1.0$ vs.\ $0.3$). At equal $7.344$ mean DoF (Fig.~\ref{fig:vis_layout_local}a, Table~\ref{tab:vis_layout}), the learned selector reaches $\mathbf{7.227}$ norm.\ px ($51.39\%$ $\le3$\,px pass), beating equal-budget BIC ($-0.477$, CI $[-0.619,-0.346]$), layout-mismatched choices ($-0.589$, $[-0.812,-0.394]$), support LOOCV ($-0.730$, $[-0.971,-0.480]$), and fixed $8$-DoF ($-0.814$), led by compact-round supports ($12.452$ vs.\ $13.986$ BIC); Fig.~\ref{fig:vis_qual}(c--d) contrasts compact ($6$-DoF) and wide ($8$-DoF) fits.

\subsection{When does a similarity fit suffice?}
\label{sec:vis_local}

\begin{figure}[t]
\centering
\includegraphics[width=0.90\textwidth]{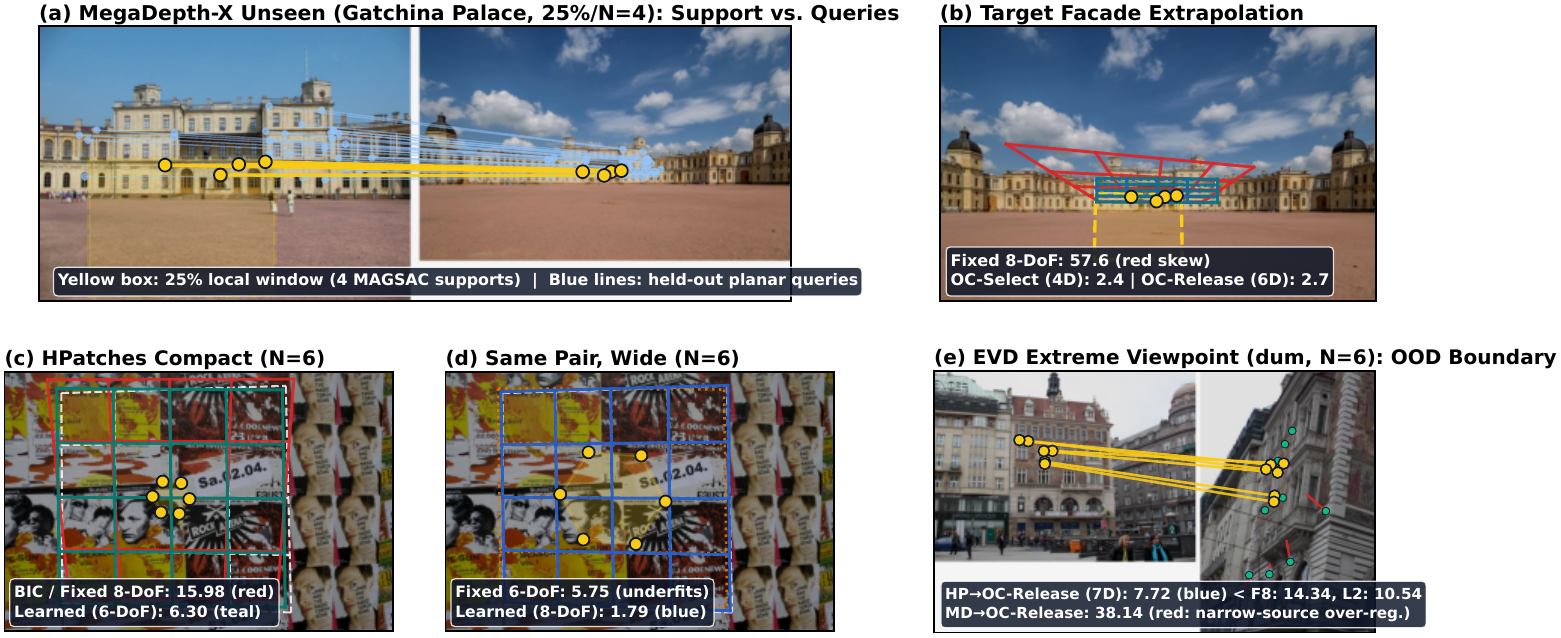}
\caption{\textbf{Qualitative visual extrapolation and OOD boundaries (norm.\ px).} (a--b) Unseen MegaDepth-X (\emph{Gatchina Palace}, $25\%/4$): OC-Select and OC-Release prevent $8$-DoF skyward skew. (c--d) Paired HPatches (\emph{v\_sunseason}, $N{=}6$): compact support selects $6$-DoF; wide support selects $8$-DoF. (e) EVD (\emph{dum}, $N{=}6$): HPatches prior transfers (blue), whereas narrow-span MegaDepth-X prior over-regularizes (red).}
\label{fig:vis_qual}
\end{figure}

Sampling \texttt{USAC\_MAGSAC} inliers within $15\%,25\%,40\%,100\%$ area windows at $N\in\{4,6,10,20,\mathrm{All}\}$ (Table~\ref{tab:vis_local}, Figs.~\ref{fig:vis_layout_local}b,~\ref{fig:vis_qual}a--b), scene structure determines whether sub-affine simplification pays off. At $15\%/4$ on unseen MegaDepth-X facades, OC-Select chooses $4$-DoF similarity on $179/250$ tasks ($4.87$ mean DoF), cutting fixed $8$-DoF error from $56.239$ to $\mathbf{24.494}$ norm.\ px ahead of affine-based OC-Release ($27.104$; depth-induced planar scoring concurs: $56.143\to24.313$ vs.\ $26.923$). At $15\%/4$ on HPatches, OC-Select chooses similarity on only $75/218$ tasks and trails OC-Release ($31.962$ vs.\ $23.763$). Once $25\%/6$ supports an affine base, OC-Release leads OC-Select on both benchmarks, with perspective $\ell_2$ competitive in-domain; at Full$/20$, OC-Select recovers $8.00/7.96$ DoF. Across all $20$ window--budget cells per domain (Table~\ref{tab:app_vis_grid}), losses exceeding fixed $8$-DoF by ${>}0.5$ norm.\ px occur in $0/20$ cells for OC-Select (both domains) and $0/20$ and $3/20$ for OC-Release (vs.\ $10/20$ and $3/20$ for GRIC), while $\ell_2$ attains the lowest in-domain $20$-cell mean ($5.253/8.823$ vs.\ $5.663/9.246$). At matched mean DoF on real matches, adding two DLT spectral features improves over linear count-and-residual predictors in all four settings with little further gain from hull area, whereas residuals alone remain competitive on regular six-point layouts (Tables~\ref{tab:inputs}--\ref{tab:examples}).

\begin{table}[t]
\centering
\caption{Visual local occlusion scan on budget-met tasks (norm.\ cap100 RMSE; mean DoF).}
\label{tab:vis_local}
\scriptsize
\setlength{\tabcolsep}{3.4pt}
\begin{adjusttable}\begin{tabular}{llrrrrrrrr}
\toprule
Domain & Window / $N$ & Tasks & Fixed 8 & GRIC & BIC & LOOCV (DoF) & OC-Select (DoF) & OC-Release (DoF) & Persp.\ $\ell_2$ \\
\midrule
HPatches & 15\% / 4 & 218 & 48.761 & 33.124 & 37.961 & 36.754 (4.95) & 31.962 (6.39) & 23.763 (6.92) & \textbf{21.233} \\
(51 seq.) & 25\% / 6 & 230 & 8.084 & 13.800 & 7.949 & 12.034 (7.37) & 7.847 (7.86) & \textbf{5.744} (7.62) & 5.747 \\
 & 40\% / 10 & 219 & 2.416 & 3.086 & 2.416 & 2.399 (7.80) & 2.416 (8.00) & \textbf{2.305} (7.85) & 2.467 \\
 & Full / 20 & 235 & \textbf{0.763} & 0.791 & \textbf{0.763} & \textbf{0.763} (7.95) & \textbf{0.763} (8.00) & 0.764 (7.98) & \textbf{0.763} \\
\midrule
MegaDepth-X & 15\% / 4 & 250 & 56.239 & 25.058 & 28.502 & 24.885 (4.69) & \textbf{24.494} (4.87) & 27.104 (6.24) & 27.030 \\
(14 unseen & 25\% / 6 & 249 & 14.420 & 9.337 & 9.382 & 9.249 (5.96) & 9.069 (5.47) & 8.474 (6.32) & \textbf{7.831} \\
landmarks) & 40\% / 10 & 193 & 4.989 & 5.480 & 4.656 & 4.920 (7.08) & 4.622 (6.85) & 4.847 (6.70) & \textbf{4.524} \\
 & Full / 20 & 251 & 1.743 & 1.990 & 1.745 & \textbf{1.736} (7.85) & 1.747 (7.96) & 1.874 (7.30) & 1.787 \\
\bottomrule
\end{tabular}\end{adjusttable}
\end{table}

\subsection{Effective perspective span and cross-domain transfer}
\label{sec:vis_span_transfer}

\begin{figure}[t]
\centering
\includegraphics[width=\textwidth]{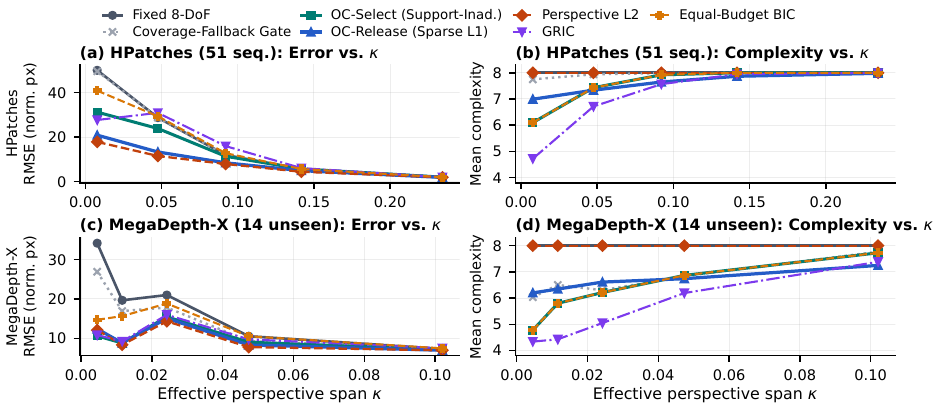}
\caption{\textbf{Effective perspective span $\kappa$ and mean visual complexity.} Support-inadequacy-checked OC-Select and OC-Release increase complexity across $\kappa$ quintiles (b, d) while cutting low-$\kappa$ error (a, c).}
\label{fig:vis_span}
\end{figure}

Stratifying post-hoc by effective perspective span $\kappa=\|(h_7^{\mathrm{gt}},h_8^{\mathrm{gt}})\|_2\sqrt{\operatorname{Area}_{\mathrm{hull}}}$ (never used as an input), mean complexity rises nondecreasingly across $\kappa$ quintiles for both methods ($6.10{\to}8.00$ and $4.78{\to}7.73$ for OC-Select; $6.99{\to}7.98$ and $6.20{\to}7.25$ for OC-Release; Fig.~\ref{fig:vis_span}). Replacing coverage fallback with support-inadequacy checking cuts lowest-$\kappa$ quintile error by $18.33$ and $16.27$ norm.\ px ($31.216$ vs.\ $49.542$; $10.616$ vs.\ $26.881$) and improves HPatches$\leftrightarrow$MegaDepth-X transfer by $-4.081$ and $-1.013$ (CIs exclude zero); under top-$30\%\to$bottom-$30\%$ $\kappa$ transfer, OC-Release cuts $8$-DoF error by $48\%$ ($36.211{\to}18.944$) and $65\%$ ($28.637{\to}10.002$). Across full cross-domain transfer including capped feature-missing tasks (Table~\ref{tab:vis_transfer}), both methods beat fixed $8$-DoF between HPatches and MegaDepth-X: OC-Release leads OC-Select toward MegaDepth-X ($36.923$ vs.\ $37.398$, where LOOCV reaches $36.726$ on narrow facades), while OC-Select leads toward wider-viewpoint HPatches ($\mathbf{22.237}$ vs.\ $24.557$ LOOCV).

\paragraph{Where does sparse perspective adjustment help?}
Stratifying the $4{,}467$ evaluable MegaDepth-X$\to$HPatches tasks post-hoc by standardized perspective shift (excluding $753$ capped feature-missing tasks; Table~\ref{tab:app_vis_shift}), $\ell_2$ edges $\ell_1$ by $0.389$ norm.\ px in the bottom $80\%$, whereas $\ell_1$ leads by $\mathbf{3.339}$ in the top $20\%$ ($16.410$ vs.\ $19.749$, $916$ tasks, CI $[-4.706, -2.117]$; pooled CI includes zero). On EVD, $\ell_1$ beats $\ell_2$ from both sources (Fig.~\ref{fig:transfer_symmetry}a), though MegaDepth-X trails fixed $8$-DoF ($19.108$ vs.\ $17.174$). After per-variant source tuning, sharing or swapping the two perspective scales degrades transfer between HPatches and MegaDepth-X (Table~\ref{tab:axes}).

\begin{table}[t]
\centering
\caption{Visual three-domain frozen transfer with capped failures (norm.\ cap100 RMSE; mean DoF).}
\label{tab:vis_transfer}
\scriptsize
\setlength{\tabcolsep}{4.0pt}
\begin{adjusttable}\begin{tabular}{lrrrrrr}
\toprule
Direction & Tasks / Grps & Fixed 8 & LOOCV (DoF) & OC-Select (DoF) & OC-Release (DoF) & Persp.\ $\ell_2$ \\
\midrule
HPatches $\to$ MegaDepth-X & 7,085 / 14 & 41.932 & \textbf{36.726} (6.88) & 37.398 (7.40) & 36.923 (7.37) & 36.866 \\
MegaDepth-X $\to$ HPatches & 5,220 / 51 & 23.552 & 24.557 (7.22) & \textbf{22.237} (7.59) & 22.977 (7.18) & 23.289 \\
HPatches $\to$ EVD (OOD) & 85 / 12 & 17.174 & 21.992 (7.08) & 17.226 (7.92) & \textbf{16.172} (7.74) & 17.945 \\
MegaDepth-X $\to$ EVD (OOD) & 85 / 12 & \textbf{17.174} & 21.992 (7.08) & 17.952 (7.60) & 19.108 (7.14) & 22.120 \\
\bottomrule
\end{tabular}\end{adjusttable}
\end{table}

\section{Satellite RPC Recovery across Physical Scales}
\label{sec:rpc}

\paragraph{Datasets and protocol.}
We evaluate RPC recovery on Jacksonville (\textbf{JAX}: $24$ WorldView-3 cameras, $20$ dates) and Omaha (\textbf{OMA}: $43$ cameras, $43$ dates) from DFC2019~\cite{bosch2019semantic}, plus \textbf{San Fernando} ($50$ images, $38$ dates, $8$ LiDAR sites) from MVS3DM~\cite{bosch2016mvs3dm}, projecting reference RPCs onto DSM/LiDAR terrain with $N{=}30$ noisy supports ($0.5$\,px Gaussian, unless scanning $N$) and $512$ independent queries. Local splits use $3$-fold date hold-out; transfer trains on all source dates, scored by date-macro cap100 RMSE (px) with $4{,}000$ date-bootstrap paired $95\%$ CIs.

\subsection{Learning the cost of changing each coefficient}
\label{sec:rpc_l1_l2}

To compare penalties without fixed-$\beta$ bias, we tune $\beta$ by inner source-date CV per region, fold, coverage ($0.25,1.0$), budget, and method on $870$ windows ($73{,}080$ outer fits: $41{,}760$ source-scaled over $[0.01,100]$ and $31{,}320$ isotropic over $[1,10^6]$; Table~\ref{tab:rpc_budget}). On local $N{=}30$, freeing $14$ low-order terms under isotropic $\ell_1$ cuts error from $1.342$ to $0.511$\,px, whereas penalizing all $78$ terms at $\mu{=}0$ with source RMS scales reaches $0.391$\,px ($0.374$\,px with source centers and stds). Tuned source-centered $\ell_1$ beats $\ell_2$ at every budget (all CIs exclude zero).

At $N{=}30$, local task medians of source-centered $\ell_1$ and $\ell_2$ match ($0.277$ vs.\ $0.276$\,px), yet across cities $\ell_1$ lowers median ($0.380$ vs.\ $0.417$), P90 ($0.574$ vs.\ $0.640$), task mean ($0.444$ vs.\ $0.807$; Table~\ref{tab:app_rpc_tail}), and date-macro RMSE ($0.635$ vs.\ $1.518$), with $0/6{,}960$ cross-city ${>}10$\,px errors across budgets (vs.\ $46$ for $\ell_2$). JAX and OMA share $12/15$ top updated high-order terms and regularization removes all $20$--$37$ Top-$15$ OLS poles (Table~\ref{tab:app_topk}); dynamic $\ell_1$ matches regularized Top-$15$ on OMA ($0.562$\,px) and leads on JAX ($0.681$ vs.\ $0.776$ local; $0.690$ vs.\ $0.722$ transfer).

\begin{table}[t]
\centering
\caption{Source-date CV-tuned RPC penalties ($73{,}080$ outer fits, $0$ failures; cap100 RMSE in px and ${>}10$\,px rate). Src-Scale ($\mu{=}0$, RMS $s_j$) and Src-Ctr ($\mu_j$, std $s_j$) penalize all $78$ terms; Iso $\ell_2$ spans $10.28$--$91.26$\,px.}
\label{tab:rpc_budget}
\scriptsize
\setlength{\tabcolsep}{2.6pt}
\begin{adjusttable}\begin{tabular}{lrcccccc}
\toprule
Scope & $N$ & Iso L1LS ($s{=}1$) & Lay.\ Iso $\ell_1$ & Src-Scale $\ell_1$ & Src-Ctr $\ell_1$ & Src-Ctr $\ell_2$ & Src $\ell_1 - \ell_2$ (95\% CI) \\
\midrule
All & 15 & 5.383 (0.3\%) & 4.565 (4.9\%) & \textbf{0.935} (0.0\%) & 0.937 (0.0\%) & 1.911 (2.7\%) & $-$0.974 [$-$1.924, $-$0.435] \\
 & 20 & 3.203 (0.4\%) & 1.919 (1.4\%) & 0.741 (0.0\%) & \textbf{0.738} (0.0\%) & 1.569 (1.8\%) & $-$0.832 [$-$1.801, $-$0.307] \\
 & 30 & 1.419 (0.1\%) & 1.136 (1.2\%) & 0.555 (0.0\%) & \textbf{0.548} (0.0\%) & 1.198 (0.8\%) & $-$0.650 [$-$1.500, $-$0.204] \\
 & 50 & 1.244 (0.2\%) & 0.632 (0.5\%) & 0.420 (0.0\%) & \textbf{0.417} (0.0\%) & 0.919 (0.4\%) & $-$0.502 [$-$1.222, $-$0.127] \\
\midrule
Local & 30 & 1.342 (0.1\%) & 0.511 (0.0\%) & 0.391 (0.0\%) & \textbf{0.374} (0.0\%) & 0.558 (0.5\%) & $-$0.184 [$-$0.526, $-$0.008] \\
Transfer & 30 & 1.457 (0.1\%) & 1.449 (1.8\%) & 0.637 (0.0\%) & \textbf{0.635} (0.0\%) & 1.518 (1.0\%) & $-$0.884 [$-$1.990, $-$0.298] \\
\bottomrule
\end{tabular}\end{adjusttable}
\end{table}

\subsection{Low-order regularization and the onset of high-order updates}
\label{sec:rpc_scale}

\begin{figure}[t]
\centering
\includegraphics[width=\textwidth]{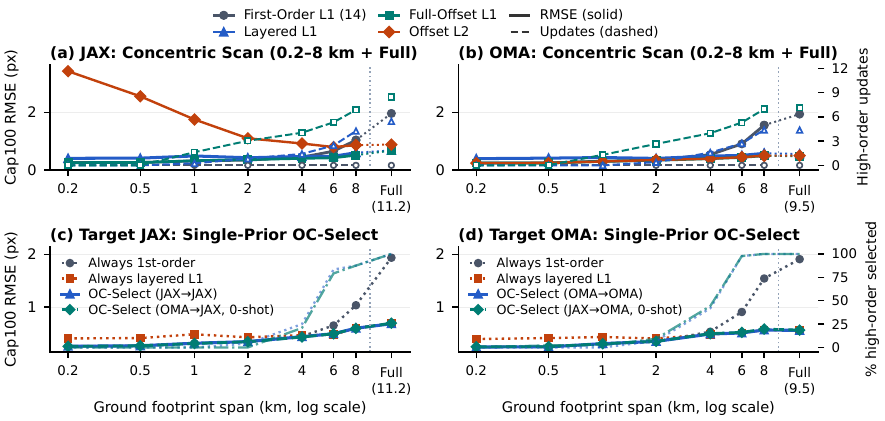}
\caption{\textbf{Changing the RPC footprint.} (a--b) Scale-specific concentric scans ($0.2$--$8$\,km + native full). (c--d) Single-prior discrete OC-Select transfers across cities (dashed teal) near local hold-out (solid blue; Full-Offset comparison in Table~\ref{tab:rpc_selector}).}
\label{fig:rpc_scale_selector}
\end{figure}

On matched $200{\times}200$\,m patches across all three cities ($904$ windows), first-, second-, and third-order fits agree within $10^{-6}$\,px. Scanning concentric $0.2$--$8$\,km USGS 3DEP (GEOID18) footprints on all $24$ JAX and $43$ OMA cameras with scale-specific priors (Fig.~\ref{fig:rpc_scale_selector}a--b, Table~\ref{tab:app_scale}) exposes two regimes. At $0.2$\,km, both layered and Full-Offset $\ell_1$ make zero high-order updates, yet penalizing the $14$ low-order offsets lowers RMSE from $0.410{\to}0.261$\,px (JAX) and $0.398{\to}0.248$\,px (OMA). From $2$ to $8$\,km on JAX, median height span stays flat ($13.0$--$13.8$\,m) while horizontal span drives first-order error from $0.349{\to}1.037$\,px; Full-Offset raises high-order updates from $3.04{\to}6.88$ to reach $0.518$\,px (offset $\ell_2$ edges OMA $1$\,km: $0.299$ vs.\ $0.303$). A four-order scan across $40$ San Fernando LiDAR tiles ($850$ windows, $0.1$--$2$\,km; Table~\ref{tab:app_multiscale_order}) agrees within $0.012$\,px across cities at $0.2$--$1$\,km before affine-$8$ rises at $2$\,km ($0.673$ vs.\ $0.357/0.346$\,px for 1st/2nd).

\subsection{Transferring coefficient scales across footprints}
\label{sec:rpc_collapse}

\begin{figure}[t]
\centering
\includegraphics[width=0.83\textwidth]{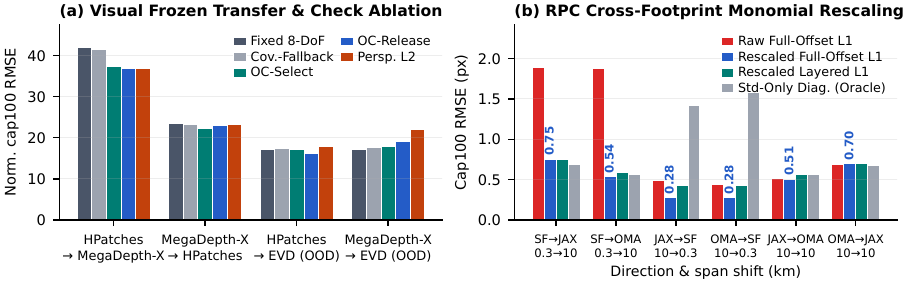}
\caption{\textbf{Transfer under two geometric shifts.} (a) Visual cross-domain viewpoint transfer. (b) Satellite cross-footprint RPC transfer before and after support-only monomial rescaling.}
\label{fig:transfer_symmetry}
\end{figure}

In window-normalized coordinates, median high-order standard deviations on native San Fernando (${\sim}300$\,m) are $666\times$ and $394\times$ smaller than on JAX and OMA (${\sim}10$\,km), locking an unadjusted San Fernando prior to $0.08/0.07$ active updates ($1.892/1.878$\,px). Support-only rescaling (Eq.~\eqref{eq:monomial_cov}, Fig.~\ref{fig:transfer_symmetry}b) cuts San Fernando$\to$JAX/OMA Full-Offset RMSE to $\mathbf{0.753/0.537}$\,px and reverse JAX/OMA$\to$San Fernando error from $0.488/0.445$ to $\mathbf{0.280/0.279}$\,px (between JAX and OMA, $0.512{\to}0.507$ and $0.688{\to}0.698$). Across all $435$ native windows ($5{,}220$ fits; Table~\ref{tab:rpc_collapse}), fixed-$\beta{=}1$ rescaled Full-Offset $\ell_1$ beats target-CV isotropic layered $\ell_1$ ($\beta\in[10^4,10^7]$) in all six directions.

\subsection{One prior across scales: sparse updates versus discrete order selection}
\label{sec:rpc_selector}

Finally, we learn a single native-window prior per source split and deploy it with fixed $\beta{=}1$ and Eq.~\eqref{eq:monomial_cov} rescaling from $30$ target supports---without target scale labels---across eight JAX/OMA scales ($0.2$--$8$\,km plus native full, $1{,}072$ tasks; Table~\ref{tab:rpc_selector}). Full-Offset $\ell_1$ achieves the lowest eight-scale mean RMSE in all four local and cross-city directions ($\mathbf{0.404}$\,px on JAX; $\mathbf{0.370/0.378}$\,px on OMA), though discrete OC-Select (choosing between first-order and layered fits, Fig.~\ref{fig:rpc_scale_selector}c--d) can lead at individual intermediate scales ($-0.006$\,px at OMA$\to$JAX $2$\,km) and halves mean high-order updates ($3.15{\to}1.35$ on OMA$\to$JAX; $3.48{\to}1.45$ on JAX$\to$OMA) at a small accuracy cost ($0.023$ and $0.040$\,px, CIs exclude zero). Transferred zero-shot to $850$ San Fernando LiDAR windows ($0.1$--$2$\,km, $1{,}700$ tasks; Table~\ref{tab:app_sf_zeroshot}), Full-Offset reaches $\mathbf{0.293/0.291}$\,px while OC-Select picks first-order on $98.0\%/99.3\%$ of windows to reach $0.296/0.293$\,px (both paired CIs include zero). Sharing high-order weights within blocks and degrees costs $0.055/0.107$\,px across cities after separate source tuning, with fixed-$\beta{=}1$ losses concentrated at wide footprints (Table~\ref{tab:weights}).

\begin{table}[t]
\centering
\caption{Single-prior RPC deployment without target scale labels ($2{,}772$ tasks, $0$ failures; date-macro cap100 RMSE in px across scales; window-mean 1st-order rate and $|z_j|{>}10^{-8}$ high-order updates).}
\label{tab:rpc_selector}
\scriptsize
\setlength{\tabcolsep}{2.2pt}
\begin{adjusttable}\begin{tabular}{@{}lcccccc@{}}
\toprule
Direction (Scales) & \% 1st & Always 1st & Always Lay. & OC-Select (act.) & Full-Off.\ $\ell_1$ (act.) & Full $-$ Sel (95\% CI) \\
\midrule
JAX $\to$ JAX (8 sc., local) & 62.5\% & 0.660 & 0.498 & 0.429 (1.34) & \textbf{0.404} (3.37) & $-$0.025 [$-$0.041, $-$0.009] \\
OMA $\to$ JAX (8 sc., 0-shot) & 64.1\% & 0.658 & 0.498 & 0.427 (1.35) & \textbf{0.404} (3.15) & $-$0.023 [$-$0.034, $-$0.011] \\
OMA $\to$ OMA (8 sc., local) & 56.7\% & 0.757 & 0.474 & 0.412 (1.44) & \textbf{0.370} (3.15) & $-$0.042 [$-$0.050, $-$0.034] \\
JAX $\to$ OMA (8 sc., 0-shot) & 55.5\% & 0.758 & 0.480 & 0.418 (1.45) & \textbf{0.378} (3.48) & $-$0.040 [$-$0.049, $-$0.032] \\
\midrule
JAX $\to$ SF LiDAR (0.1--2\,km, 0-shot) & 98.0\% & 0.295 & 0.421 & 0.296 ($<$0.01) & \textbf{0.293} (0.56) & $-$0.0027 [$-$0.0057, +0.0004] \\
OMA $\to$ SF LiDAR (0.1--2\,km, 0-shot) & 99.3\% & 0.293 & 0.421 & 0.293 ($<$0.01) & \textbf{0.291} (0.50) & $-$0.0014 [$-$0.0050, +0.0023] \\
\bottomrule
\end{tabular}\end{adjusttable}
\end{table}

\section{Discussion, Limitations, and Conclusion}
\label{sec:conclusion}

\textbf{Geometry and model structure.} Observation geometry determines how much complexity is warranted, while model structure determines how parsimony can be achieved. Homographies have two perspective terms above affine: tight support favors $4$-DoF similarity ($72\%$ on $15\%/4$ MegaDepth-X vs.\ $34\%$ on HPatches), while continuous shrinkage adjusts two offsets once affine holds. RPCs add $64$ disparate-scale terms above $14$ base terms, where span-rescaled $\ell_1$ over all $78$ offsets releases high-order terms as span grows ($0$ at $0.2$\,km to $6.88$ at $8$\,km on JAX).
\textbf{Learning parsimonious structure.} Instead of fixing one subspace or active set, learning extracts what a few target points cannot reveal: how support geometry predicts query risk and how each coordinate varies, so observations decide which freedoms to release. Prior learning is parsimonious too: compact features guide selection (Table~\ref{tab:inputs}) and per-coordinate scales avoid a full covariance, yet pooling scales hurts cross-dataset and wide-span transfer (Tables~\ref{tab:axes}--\ref{tab:weights}), while source centers transfer less reliably (Table~\ref{tab:center}) and grouping alters $0.1$--$2$\,km error by ${\approx}0.001$\,px.
\textbf{Limitations and conclusion.} Tests use \texttt{USAC\_MAGSAC} inliers ($12$ EVD pairs) and simulated DSM/LiDAR RPCs; surveyed control and other sensors remain open. Compact priors let few-shot fits match complexity to each scene's observations.


\clearpage
\bibliography{reference}

\appendix
\setcounter{table}{0}
\renewcommand{\thetable}{A\arabic{table}}
\renewcommand{\theHtable}{A\arabic{table}}
\setcounter{figure}{0}
\renewcommand{\thefigure}{A\arabic{figure}}
\renewcommand{\theHfigure}{A\arabic{figure}}

\section{Model Selection Diagnostics and Prior Ablations for Both Camera Families}
\label{app:pca}

A natural alternative to observation-conditioned adaptation is compressing source homographies into a fixed low-dimensional PCA subspace. Across $106$ held-out HPatches viewpoint pairs, a $6$-D PCA subspace captures ${\approx}99\%$ of source coefficient variance, yet the \emph{oracle} reprojection error lower bound inside that $6$-D subspace still exceeds $3$\,px on $103/106$ pairs (median $19.83$\,px; $4$-D PCA median $29.45$\,px, failing $106/106$). Retaining directions by coefficient variance discards pixel-critical perspective terms; effective parsimony must retain the candidate family and condition adaptation on task support observations.

Table~\ref{tab:vis_layout} reports full paired statistics for the HPatches controlled layout intervention (Section~\ref{sec:vis_layout}, Fig.~\ref{fig:vis_layout_local}a). Tables~\ref{tab:app_vis_grid} and~\ref{tab:app_vis_shift} detail the $20$-grid max-regret audit (Section~\ref{sec:vis_local}) and post-hoc shift stratification comparing OC-Release ($\ell_1$) against perspective $\ell_2$ (Section~\ref{sec:vis_span_transfer}).

\begin{table}[!htbp]
\centering
\caption{Controlled paired layout intervention on HPatches viewpoint ($51$ sequences, $2{,}448$ tasks, fixed $N{=}6$ and shared noise per block; \textbf{bold} marks lowest RMSE and highest pass rate).}
\label{tab:vis_layout}
\scriptsize
\setlength{\tabcolsep}{4.5pt}
\begin{adjusttable}\begin{tabular}{lcccc}
\toprule
Rule & Mean DoF & Norm.\ cap100 RMSE & $\le 3$\,px Pass & $\Delta$ vs.\ Matched BIC (95\% CI) \\
\midrule
Learned Selector & 7.344 & \textbf{7.227} & \textbf{51.39\%} & $-$0.477 [$-$0.619, $-$0.346] \\
Equal-Budget BIC & 7.344 & 7.704 & 50.98\% & --- \\
Layout-Mismatched (same DoF) & 7.344 & 7.816 & 46.11\% & +0.112 \\
Support LOOCV & 7.234 & 7.958 & 50.74\% & +0.254 \\
Fixed 8-DoF Homography & 8.000 & 8.041 & 46.69\% & +0.337 \\
\bottomrule
\end{tabular}\end{adjusttable}
\end{table}

\paragraph{What information does the selector need?}
Table~\ref{tab:vis_layout} uses a dedicated $12$-feature predictor of $\log(1+e_k)$ with a $0.5$ tolerance after inversion, whereas Table~\ref{tab:inputs} retrains the log-ratio selector of Section~\ref{sec:method_oc_select} on real source folds and freezes it for synthetic layout tests; absolute errors across these two protocols are not interchangeable. For the paired ablations in Tables~\ref{tab:inputs} and~\ref{tab:axes}--\ref{tab:center}, we report capped query RMSE differences with $95\%$ confidence intervals from $4{,}000$ paired resamples of sequences, landmarks, or target dates, without multiplicity correction.

\begin{table}[!htbp]
\centering
\caption{Selector inputs at matched mean DoF (normalized pixels). Positive differences favor the six-feature spectral model in (a) and the full seven-feature model in (b); H denotes HPatches and M denotes MegaDepth-X.}
\label{tab:inputs}
\scriptsize
\begin{tabular*}{0.88\linewidth}{@{\extracolsep{\fill}}lrrcc@{}}
\toprule
\multicolumn{5}{@{}l}{(a) Real matches: baseline minus six-feature spectral predictor}\\
Target setting & Tasks & DoF & Linear & Quadratic\\
\midrule
H & 4,467 & 7.727 & $+0.986\ [0.608, 1.397]$ & $+0.983\ [0.617, 1.386]$\\
M & 4,886 & 6.335 & $+0.273\ [0.096, 0.444]$ & $+0.249\ [0.065, 0.446]$\\
H$\to$M & 4,886 & 7.105 & $+1.704\ [1.214, 2.233]$ & $+1.417\ [0.971, 1.916]$\\
M$\to$H & 4,467 & 7.509 & $+0.400\ [0.214, 0.603]$ & $+0.034\ [-0.173, 0.239]$\\
\bottomrule
\end{tabular*}

\smallskip
\begin{tabular*}{0.88\linewidth}{@{\extracolsep{\fill}}lrrrrr@{}}
\toprule
\multicolumn{6}{@{}l}{(b) Six-point synthetic layouts: linear baseline minus full predictor}\\
Mean DoF & Regular & $t=0.2$ & $t=0.4$ & Random (QR) & Two clusters\\
\midrule
7.000 & $-0.556$ & $-0.722$ & $-0.518$ & $-0.703$ & ---\\
7.344 & $-0.320$ & $-0.306$ & $+0.024$ & $+0.046$ & $+5.534$\\
7.750 & $+0.207$ & $+0.165$ & $+0.540$ & $+0.507$ & $+5.372$\\
\bottomrule
\end{tabular*}
\end{table}

The linear baseline uses $\log N$ and three log-transformed support residuals, while the quadratic baseline adds squares and pairwise interactions. Appending the two DLT spectral features---which reflect both correspondence geometry and noise---yields the six-feature spectral predictor; further adding hull area recovers the seven-feature model (omitting hull area changes error by $-0.129, +0.017, -0.317, +0.053$ in panel~(a) order). We average equally over groups on budget-met tasks with valid features. For post-hoc diagnosis only, we match the full predictor's mean DoF or a target budget by adding $(0,\lambda,2\lambda)$ to the three order scores and mixing adjacent policies at discrete jumps without using query labels; bootstrap intervals hold the matched policies fixed.

In panel~(b), each layout comprises $2{,}448$ tasks. Continuous hexagon perturbations ($t$ in radians, averaged over two paths) and random QR layouts preserve the pre-noise centroid and spatial covariance, whereas the separate $4{+}2$ two-cluster stress test relaxes this constraint. At $7.344$ DoF, the regular-layout difference is $-0.320$ $[-0.497, -0.170]$; perturbing vertices to $t=0.4$ shifts this contrast by $+0.344$ $[0.076, 0.606]$, with the resulting difference spanning zero. Compact, elongated layouts account for roughly $80\%$ of the regular-layout gap, confirming that weak perspective constraints alone do not justify dropping to a similarity fit.

\paragraph{Which order works on individual layouts?}
Table~\ref{tab:examples} illustrates representative six-point HPatches tasks ($529$ queries per row; images $1{\to}2$ except \emph{fest}, which uses $1{\to}6$), contrasting retrospective candidate errors against the deployment choice of the frozen seven-feature OC-Select prior to budget matching. These individual cases illustrate decision boundaries rather than population frequencies.

\begin{table}[!htbp]
\centering
\caption{Representative six-point HPatches tasks ($529$ queries; norm.\ cap100 RMSE for fixed $4/6/8$-DoF fits; \textbf{bold} marks the retrospective minimum, and Selected DoF gives the deployed seven-feature OC-Select decision).}
\label{tab:examples}
\scriptsize
\setlength{\tabcolsep}{4.5pt}
\begin{adjusttable}\begin{tabular}{llrrrr}
\toprule
Sequence (repeat) & Support layout & 4 DoF & 6 DoF & 8 DoF & Selected DoF\\
\midrule
\emph{apprentices} (1) & Compact, round, two clusters & \textbf{5.90} & 21.25 & 100.00 & 4\\
\emph{samples} (0) & Compact, round, regular & 11.88 & \textbf{5.98} & 22.17 & 8\\
\emph{abstract} (0) & Wide, round, regular & 15.58 & 14.64 & \textbf{1.89} & 8\\
\emph{tabletop} (0) & Compact, thin, regular & 37.63 & 7.99 & \textbf{5.90} & 8\\
\emph{tabletop} (0) & Compact, thin, random (QR) & 36.51 & \textbf{8.17} & 22.19 & 8\\
\emph{fest} (4) & Compact, thin, regular & 69.85 & 20.66 & \textbf{7.84} & 8\\
\bottomrule
\end{tabular}\end{adjusttable}
\end{table}

On \emph{apprentices}, even the affine fit extrapolates poorly across the $4{+}2$ cluster geometry, and selecting $4$-DoF similarity avoids the capped projective failure. On \emph{samples}, the fixed affine fit is retrospectively best; continuous OC-Release ($\ell_1$) reaches $10.32$ norm.\ px, improving on the selected homography ($22.17$) though remaining above the fixed affine fit. Conversely, the wide \emph{abstract} support benefits substantially from retaining full perspective. On \emph{tabletop}, redistributing points at fixed pre-noise centroid and covariance lowers the projective support residual from $0.25$ to $0.14$ while query error rises from $5.90$ to $22.19$, with OC-Select retaining $8$ DoF in both cases. Finally, on \emph{fest}, OC-Select retains $8$ DoF at deployment ($7.84$); only under the post-hoc $7.344$-DoF diagnostic cap is the full predictor forced down to $4$ DoF ($69.85$) while the residual baseline retains $8$ DoF, illustrating that narrow layouts can still require perspective.

\paragraph{How finely should source scales vary?}
For visual OC-Release, holding the source center fixed and tuning $\beta$ independently per variant via source-group CV shows that sharing or swapping the two perspective inverse scales degrades HPatches local accuracy and cross-domain transfer in both directions (Table~\ref{tab:axes}). Regularization tuning interacts with scale shape: when the original per-axis $\beta$ is held fixed instead of retuned, sharing scales lowers H$\to$M error by $0.191$ norm.\ px.

\begin{table}[!htbp]
\centering
\caption{Visual perspective penalty granularity after per-variant source-group CV tuning: excess error over per-axis scales (norm.\ px). Local rows balance the $20$ window--budget cells after group averaging; transfer includes capped failures.}
\label{tab:axes}
\scriptsize
\setlength{\tabcolsep}{5pt}
\begin{tabular}{lcc}
\toprule
Setting & Shared minus per-axis & Swapped minus per-axis\\
\midrule
H & $+0.561\ [0.286, 0.856]$ & $+1.504\ [1.067, 1.950]$\\
M & $+0.014\ [-0.034, 0.068]$ & $+0.044\ [-0.045, 0.146]$\\
H$\to$M & $+0.335\ [0.083, 0.602]$ & $+0.562\ [0.268, 0.863]$\\
M$\to$H & $+0.358\ [0.267, 0.450]$ & $+0.837\ [0.648, 1.028]$\\
\bottomrule
\end{tabular}
\end{table}

\begin{table}[!htbp]
\centering
\caption{RPC high-order weight granularity at $N{=}30$ (cap100 RMSE in px). The first four error columns use fixed $\beta{=}1$; the rightmost column reports excess error after independent source-date CV tuning, balancing eight scales within each date before averaging dates equally.}
\label{tab:weights}
\scriptsize
\setlength{\tabcolsep}{4.2pt}
\begin{adjusttable}\begin{tabular}{lrrrrc}
\toprule
Source $\to$ target & Per term & Eight groups & Permuted & Global & Tuned groups minus per term\\
\midrule
OMA$\to$JAX & \textbf{0.4044} & 0.6049 & 0.4698 & 0.6166 & $+0.0548\ [0.0179, 0.0971]$\\
JAX$\to$OMA & \textbf{0.3782} & 0.6754 & 0.4740 & 0.6834 & $+0.1074\ [0.0855, 0.1292]$\\
JAX$\to$JAX & \textbf{0.4037} & 0.6368 & 0.4851 & 0.6489 & $+0.0666\ [0.0403, 0.1004]$\\
OMA$\to$OMA & \textbf{0.3705} & 0.6456 & 0.4729 & 0.6470 & $+0.0727\ [0.0593, 0.0881]$\\
\bottomrule
\end{tabular}\end{adjusttable}
\end{table}

For RPCs, holding all centers, the $14$ low-order scales, and Eq.~\eqref{eq:monomial_cov} rescaling fixed, we compare $64$ per-term high-order inverse scales against averaging globally or within eight groups defined by output coordinate (row/column), numerator vs.\ denominator, and polynomial degree (Table~\ref{tab:weights}). Permuting weights within groups ($10$ draws) preserves the weight multiset while breaking coordinate assignment, costing $+0.0679/+0.0952$\,px across cities even after independent tuning. At fixed $\beta{=}1$, grouping changes cross-city error by only $-0.0046$ to $+0.0063$\,px over $0.2$--$2$\,km but costs $+0.4003/+0.7816$\,px at $8$\,km. On the $850$ narrow San Fernando windows ($0.1$--$2$\,km), grouping changes error by $+0.0008$ $[-0.0016, 0.0033]$ from JAX and $+0.0012$ $[-0.0013, 0.0038]$ from OMA (spanning zero without establishing formal equivalence).

\begin{table}[!htbp]
\centering
\caption{RPC source center and scale factorial under the fixed-coverage protocol of Table~\ref{tab:rpc_budget} ($N{=}30$, $870$ windows, $2{,}610$ source--target tasks, independently tuned $\beta$; cap100 RMSE in px). The rightmost column isolates centering at fixed standard deviation (SD).}
\label{tab:center}
\scriptsize
\setlength{\tabcolsep}{4.5pt}
\begin{adjusttable}\begin{tabular}{lrrrrc}
\toprule
Scope & Zero, RMS & Zero, SD & Mean, RMS & Mean, SD & Mean minus zero (SD)\\
\midrule
Local & 0.3909 & 0.3875 & 0.3785 & \textbf{0.3743} & $-0.0132\ [-0.0184, -0.0083]$\\
Cross-city & 0.6369 & \textbf{0.6331} & 0.6349 & 0.6347 & $+0.0017\ [-0.0021, +0.0053]$\\
\bottomrule
\end{tabular}\end{adjusttable}
\end{table}

In the $2{\times}2$ center-by-scale factorial (Table~\ref{tab:center}), adding the source mean at fixed SD helps locally and on JAX$\to$OMA ($-0.0183$\,px) but adds $+0.0206/+0.0156$\,px from JAX/OMA to San Fernando; note that the $0.637$ vs.\ $0.635$ endpoints in Table~\ref{tab:rpc_budget} vary both center and scale statistic simultaneously.

\begin{table}[!htbp]
\centering
\caption{Visual full $20$-grid ($4$ windows $\times 5$ budgets) summary RMSE and worst-grid regression (Max Regret vs.\ Fixed $8$-DoF) on budget-met tasks (norm.\ px).}
\label{tab:app_vis_grid}
\scriptsize
\setlength{\tabcolsep}{4.0pt}
\begin{adjusttable}\begin{tabular}{llrrrrr}
\toprule
Domain & Method & 20-Grid Mean & Mean DoF & $\Delta$ vs.\ Fixed 8 & Max Regret & Grids ${>}0.5$ Worse \\
\midrule
HPatches & Fixed 8-DoF & 9.900 & 8.00 & 0.000 & +0.000 & 0 / 20 \\
(51 seq.) & GRIC & 9.758 & 7.02 & $-$0.143 & +6.209 & 10 / 20 \\
 & Equal-Budget BIC & 8.775 & 7.73 & $-$1.125 & +0.001 & 0 / 20 \\
 & Coverage-Fallback Gate & 9.648 & 7.90 & $-$0.252 & +0.020 & 0 / 20 \\
 & OC-Select (Support-Inad.) & 7.738 & 7.73 & $-$2.163 & +0.020 & 0 / 20 \\
 & OC-Release (Sparse $\ell_1$) & 5.663 & 7.68 & $-$4.237 & +0.277 & 0 / 20 \\
 & Persp.\ $\ell_2$ & \textbf{5.253} & 8.00 & $-$4.648 & +0.200 & 0 / 20 \\
\midrule
MegaDepth-X & Fixed 8-DoF & 15.648 & 8.00 & 0.000 & +0.000 & 0 / 20 \\
(14 unseen & GRIC & 9.513 & 5.43 & $-$6.135 & +1.011 & 3 / 20 \\
landmarks) & Equal-Budget BIC & 9.900 & 6.42 & $-$5.748 & +0.089 & 0 / 20 \\
 & Coverage-Fallback Gate & 13.083 & 6.73 & $-$2.564 & +0.225 & 0 / 20 \\
 & OC-Select (Support-Inad.) & 8.841 & 6.42 & $-$6.807 & +0.225 & 0 / 20 \\
 & OC-Release (Sparse $\ell_1$) & 9.246 & 6.62 & $-$6.402 & +1.435 & 3 / 20 \\
 & Persp.\ $\ell_2$ & \textbf{8.823} & 8.00 & $-$6.824 & +1.246 & 1 / 20 \\
\bottomrule
\end{tabular}\end{adjusttable}
\end{table}

\begin{table}[!htbp]
\centering
\caption{Post-hoc stratification of evaluable tasks comparing visual OC-Release ($\ell_1$) vs.\ perspective $\ell_2$ by true source-standardized perspective shift $\|z^*\|_2 = \|(\theta_{\mathrm{persp}}^{\mathrm{gt}} - \mu_{\mathrm{src}})/s_{\mathrm{src}}\|_2$ (errors in norm.\ px, shift dimensionless, ties included at the upper threshold, $4{,}000$ group-bootstrap $95\%$ CIs; \textbf{bold} denotes row-best).}
\label{tab:app_vis_shift}
\scriptsize
\setlength{\tabcolsep}{2.2pt}
\begin{adjusttable}\begin{tabular}{@{}llrrrrrr@{}}
\toprule
Setting & Shift Slice & Tasks/Grps & $\|z^*\|_2$ & Fixed 8 & OC-Release (DoF) & Persp.\ $\ell_2$ & OC-Rel.\ $-$ $\ell_2$ (95\% CI) \\
\midrule
MegaDepth-X $\to$ HPatches & All evaluable & 4,467 / 51 & 1.81 & 10.337 & \textbf{9.320} (7.18) & 9.734 & $-$0.414 [$-$0.866, +0.033] \\
 & Bottom 80\% (mild) & 3,551 / 47 & 1.31 & 9.276 & 8.005 (7.14) & \textbf{7.616} & +0.389 [+0.028, +0.740] \\
 & Top 20\% (strong) & 916 / 25 & 3.74 & 16.578 & \textbf{16.410} (7.28) & 19.749 & $-$3.339 [$-$4.706, $-$2.117] \\
 & Top 10\% (extreme) & 466 / 14 & 4.33 & \textbf{14.759} & 14.894 (7.35) & 19.275 & $-$4.381 [$-$6.132, $-$2.720] \\
\midrule
MegaDepth-X (local) & Bottom 80\% & 3,899 / 14 & 0.68 & 16.381 & 8.009 (6.58) & \textbf{7.533} & +0.476 [+0.334, +0.634] \\
 & Top 10\% & 496 / 6 & 4.06 & 29.605 & 23.123 (6.87) & \textbf{23.084} & +0.039 [$-$0.660, +0.509] \\
HPatches (local) & Bottom 80\% & 3,565 / 47 & 0.67 & 9.512 & 4.760 (7.66) & \textbf{4.412} & +0.347 [+0.146, +0.568] \\
 & Top 10\% & 454 / 14 & 2.84 & 14.296 & 10.417 (7.69) & \textbf{10.221} & +0.196 [$-$1.142, +1.840] \\
\bottomrule
\end{tabular}\end{adjusttable}
\end{table}

\paragraph{Denominator safety and MegaDepth-X landmark split.}
Because the visual denominator is affine, its minimum on the padded support rectangle occurs at a corner (a guarantee local to that box). For RPCs, we check denominator sign changes across $512$ sampled queries per fit: none occurred across $41{,}760$ tuned or $5{,}220$ rescaled cross-city fits. Across the $108$ tuned $\ell_2$ fits exceeding $10$\,px (combining local and transfer under both centering conventions), sampled $\min|d|$ ranged from $0.758$ to $0.999$ ($98/108\ge0.90$), versus $\ge0.992$ across all $20{,}880$ $\ell_1$ fits; discrete query sampling cannot exclude inter-query poles. In MegaDepth-X, $29$ of $37$ landmark archives yield depth-verified dominant vertical facades, split deterministically without landmark overlap into $15$ training landmarks ($155$ pairs, $8{,}255$ tasks) and $14$ unseen test landmarks ($134$ pairs, $7{,}085$ tasks).

\section{Fixed RPC Dictionaries and Large Errors}
\label{app:topk}

Across JAX and OMA full windows, the $15$ most frequently updated high-order RPC terms (led by column-numerator $P^2,P^3$, row-numerator $L^2$, and row-denominator $P^3$) share $12$ terms (Jaccard $12/18=0.667$). Mining training-only Top-$K$ dictionaries via inner leave-one-date-out fits for $K{=}6$ and $K{=}15$ with and without matched source-centered $\ell_1/\ell_2$ ($\beta{=}1$; Table~\ref{tab:app_topk}) shows that regularization eliminates all $20$--$37$ pole failures of Top-$15$ OLS, dynamic $\ell_1$ beats Top-$6$ OLS in all four directions (all $95\%$ CIs exclude zero), and per-task selection retains gains over regularized Top-$6/15$ on JAX while matching regularized Top-$15$ on OMA. Table~\ref{tab:app_rpc_tail} reports task-weighted median, P90, and $\le10$\,px trimmed means for tuned $\ell_1$ vs.\ $\ell_2$ (Section~\ref{sec:rpc_l1_l2}).

\begin{table}[!htbp]
\centering
\caption{Fixed training-only Top-$K$ high-order RPC ablation with and without matched regularization ($1{,}876$ fits, full windows, $N{=}30$; parentheses denote query-pole failures; \textbf{bold} denotes row-best).}
\label{tab:app_topk}
\scriptsize
\setlength{\tabcolsep}{3.5pt}
\begin{adjusttable}\begin{tabular}{lccccccc}
\toprule
Direction & Dynamic Lay.\ $\ell_1$ & Top-6 OLS & Top-6 Src $\ell_1$ & Top-6 Src $\ell_2$ & Top-15 OLS & Top-15 Src $\ell_1$ & Top-15 Src $\ell_2$ \\
\midrule
JAX $\to$ JAX & \textbf{0.681} (0) & 1.075 (0) & 0.867 (0) & 0.885 (0) & 82.813 (20) & 0.776 (0) & 0.857 (0) \\
OMA $\to$ JAX & \textbf{0.690} (0) & 1.162 (0) & 0.723 (0) & 0.756 (0) & 83.856 (20) & 0.722 (0) & 0.752 (0) \\
JAX $\to$ OMA & 0.585 (0) & 0.657 (0) & 0.577 (0) & \textbf{0.549} (0) & 59.022 (25) & 0.588 (0) & 0.556 (0) \\
OMA $\to$ OMA & 0.562 (0) & 0.639 (0) & 0.557 (0) & 0.557 (0) & 86.251 (37) & 0.562 (0) & \textbf{0.556} (0) \\
\bottomrule
\end{tabular}\end{adjusttable}
\end{table}

\begin{table}[!htbp]
\centering
\caption{Task-weighted RPC errors in px for tuned source-centered $\ell_1$ and $\ell_2$ offsets ($870$ local and $1{,}740$ transfer tasks per budget and penalty; cap100 means and $\le10$\,px trimmed means; Table~\ref{tab:rpc_budget} weights dates equally).}
\label{tab:app_rpc_tail}
\scriptsize
\setlength{\tabcolsep}{4.2pt}
\begin{adjusttable}\begin{tabular}{lrccccc}
\toprule
Scope & $N$ & Task Mean ($\ell_1 / \ell_2$) & Median ($\ell_1 / \ell_2$) & P90 ($\ell_1 / \ell_2$) & $\le 10$\,px Mean ($\ell_1 / \ell_2$) & ${>}10$\,px Rate ($\ell_1 / \ell_2$) \\
\midrule
Local & 15 & \textbf{0.496} / 0.564 & 0.417 / \textbf{0.413} & \textbf{0.744} / 0.760 & \textbf{0.496} / 0.513 & \textbf{0.00\%} / 0.23\% \\
 & 30 & \textbf{0.299} / 0.381 & 0.277 / \textbf{0.276} & \textbf{0.426} / 0.434 & \textbf{0.299} / 0.313 & \textbf{0.00\%} / 0.23\% \\
 & 50 & \textbf{0.223} / 0.237 & \textbf{0.208} / 0.209 & \textbf{0.319} / 0.326 & \textbf{0.223} / 0.237 & 0.00\% / 0.00\% \\
\midrule
Transfer & 15 & \textbf{0.759} / 1.332 & \textbf{0.594} / 0.720 & \textbf{1.298} / 1.562 & \textbf{0.759} / 0.942 & \textbf{0.00\%} / 1.15\% \\
 & 30 & \textbf{0.444} / 0.807 & \textbf{0.380} / 0.417 & \textbf{0.574} / 0.640 & \textbf{0.444} / 0.555 & \textbf{0.00\%} / 0.40\% \\
 & 50 & \textbf{0.338} / 0.649 & \textbf{0.289} / 0.313 & \textbf{0.423} / 0.452 & \textbf{0.338} / 0.414 & \textbf{0.00\%} / 0.29\% \\
\bottomrule
\end{tabular}\end{adjusttable}
\end{table}

\section{RPC Transfer across Footprints and Additional Visual Examples}
\label{app:scale_and_data}

\begin{figure}[!htbp]
\centering
\includegraphics[width=0.92\textwidth]{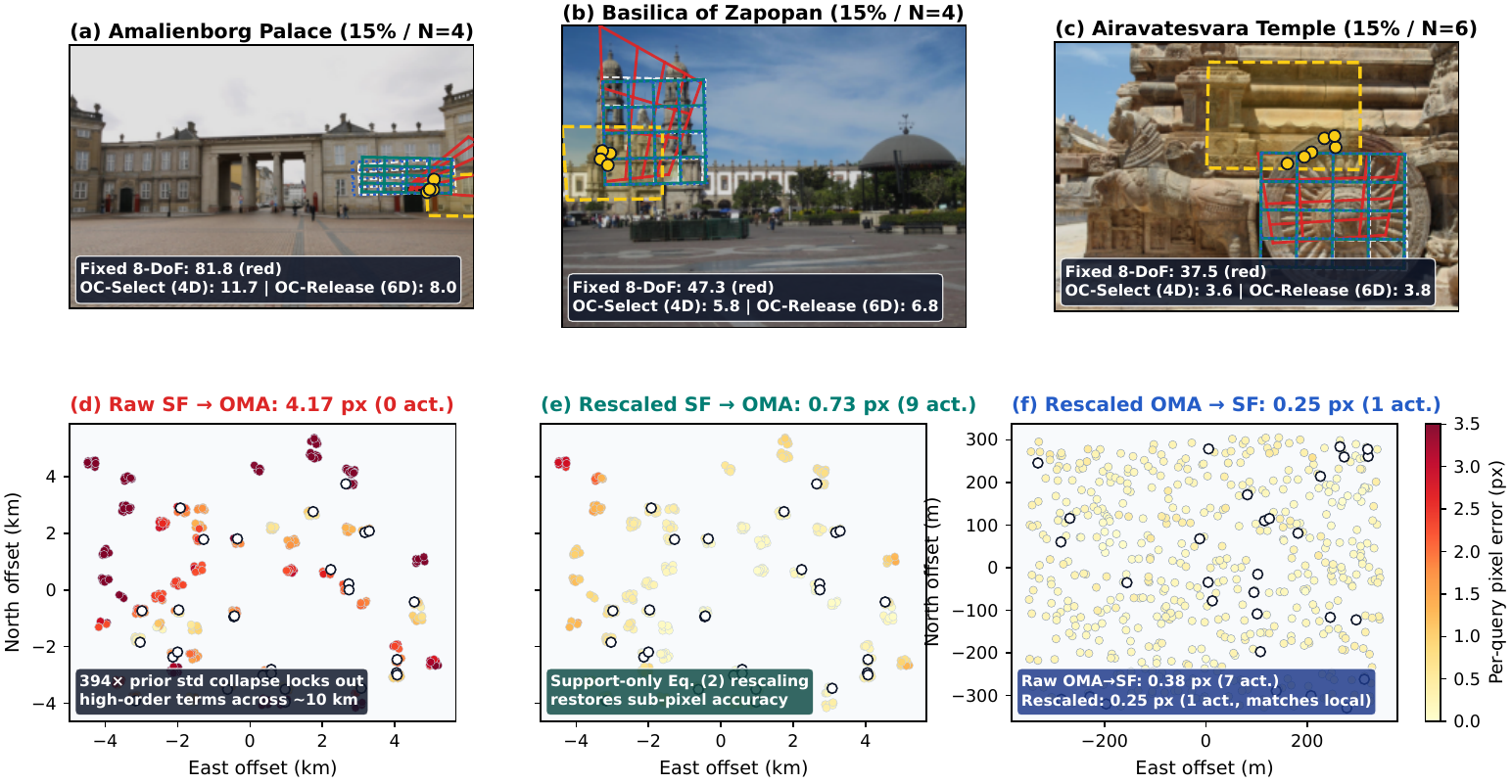}
\caption{\textbf{Extended qualitative gallery across unseen facades and cross-footprint RPC transfers.} (a--c) Unseen MegaDepth-X landmarks under $15\%$ local occlusion (\emph{Amalienborg Palace}, \emph{Basilica of Zapopan}, \emph{Airavatesvara Temple}): Fixed $8$-DoF skews (red), whereas OC-Select (teal) and OC-Release (blue) align with the facade plane (dashed white). (d--e) ${\sim}10$\,km OMA scene: raw San Fernando prior ($4.17$\,px, $0$ active terms) vs.\ Eq.~\eqref{eq:monomial_cov} rescaling ($0.73$\,px, $9$ active terms). (f) Reverse OMA$\to$San Fernando (${\sim}300$\,m LiDAR): rescaling cuts error from $0.38$ to $0.25$\,px ($1$ active term).}
\label{fig:app_gallery}
\end{figure}

Fig.~\ref{fig:app_gallery} shows additional unseen MegaDepth-X extrapolations alongside spatial RPC query residual maps before and after Eq.~\eqref{eq:monomial_cov} rescaling. Table~\ref{tab:rpc_collapse} details all six cross-footprint transfer directions (Fig.~\ref{fig:transfer_symmetry}b) against prior-free isotropic layered $\ell_1$. Table~\ref{tab:app_scale} lists exact values for the concentric USGS 3DEP scan (Fig.~\ref{fig:rpc_scale_selector}a--b; six-site $0.2$--$4$\,km replication across $6$ JAX and $6$ OMA sites with $100\%$ camera overlap confirms consistent scaling: at $4$\,km, JAX layered $\ell_1$ $0.444$ vs.\ first-order $0.453$; OMA $0.515$ vs.\ $0.552$). In the within-city four-tier diagnostic (Table~\ref{tab:app_multiscale_order}), OC-Select compares affine-8, first-order, second-order, and layered third-order fits using $(W,s_z,r_{\mathrm{first}},\log_{10}\kappa_2)$ with standardized ridge regression to $\log(1+e_k)$ and the same $+0.05$\,px rule as Section~\ref{sec:method_oc_select}. Table~\ref{tab:app_sf_zeroshot} reports per-scale zero-shot deployment onto San Fernando LiDAR without target scale labels.

\begin{table}[!htbp]
\centering
\caption{Cross-footprint RPC transfer across all $435$ native full windows ($N{=}30$; cap100 RMSE in px; \textbf{bold} denotes row-best). Isotropic layered $\ell_1$ ($\mu{=}0, s_j{=}1$) is evaluated zero-shot (source $\beta^*$) and with target $3$-fold date CV; rescaled source priors use fixed $\beta{=}1$ and zero target tuning. Nonzero failures in parentheses.}
\label{tab:rpc_collapse}
\scriptsize
\setlength{\tabcolsep}{2.5pt}
\begin{adjusttable}\begin{tabular}{lcccccc}
\toprule
Source $\to$ Target & Iso $\ell_1$ (0-shot) & Iso $\ell_1$ (Tgt CV) & Raw Off.\ $\ell_1$ & Resc.\ Off.\ $\ell_1$ & Resc.\ Lay.\ $\ell_1$ & Std-Only Diag. \\
\midrule
San Fernando $\to$ JAX & 2.012 & 0.797 & 1.892 & \textbf{0.753} & 0.754 & 0.689\textsuperscript{$\dagger$} \\
San Fernando $\to$ OMA & 2.000 & 0.670 & 1.878 & \textbf{0.537} & 0.589 & 0.566\textsuperscript{$\dagger$} \\
JAX $\to$ San Fernando & 1.744 (4f) & 0.427 & 0.488 & \textbf{0.280} & 0.428 & 1.418\textsuperscript{$\dagger$} \\
OMA $\to$ San Fernando & 1.744 (4f) & 0.427 & 0.445 & \textbf{0.279} & 0.428 & 1.584\textsuperscript{$\dagger$} \\
JAX $\to$ OMA & 0.670 & 0.670 & 0.512 & \textbf{0.507} & 0.567 & 0.565\textsuperscript{$\dagger$} \\
OMA $\to$ JAX & 0.756 & 0.797 & \textbf{0.688} & 0.698 & 0.698 & 0.677\textsuperscript{$\dagger$} \\
\bottomrule
\end{tabular}\end{adjusttable}
\par\vspace{2pt}\raggedright\scriptsize\textsuperscript{$\dagger$}Oracle diagnostic replacing source high-order std with target-domain std without rescaling means (excluded from bolding). Raw layered $\ell_1$ suffers $19$ and $3$ failures on JAX/OMA$\to$San Fernando ($6.692 / 1.489$\,px), all eliminated by rescaling.
\end{table}

\begin{table}[!htbp]
\centering
\caption{Scale-specific priors in the concentric USGS 3DEP bare-earth scan ($0.2$--$8$\,km) and native DFC full windows ($100\%$ identical camera and date inventory across scales; cap100 RMSE in px; active high-order updates of $64$ in parentheses; \textbf{bold} denotes row-best).}
\label{tab:app_scale}
\scriptsize
\setlength{\tabcolsep}{4pt}
\begin{adjusttable}\begin{tabular}{llrrrrr}
\toprule
City & Scale & Eff.\ Span / Height & First-Order $\ell_1$ & Layered $\ell_1$ (act.) & Full-Offset $\ell_1$ (act.) & Offset $\ell_2$ \\
\midrule
JAX & 0.2\,km & 195\,m / 1.6\,m & \textbf{0.261} & 0.410 (0.00) & \textbf{0.261} (0.00) & 3.417 \\
 & 0.5\,km & 495\,m / 8.0\,m & \textbf{0.263} & 0.416 (0.00) & 0.264 (0.00) & 2.550 \\
 & 1\,km & 995\,m / 8.3\,m & \textbf{0.320} & 0.491 (0.25) & 0.326 (1.62) & 1.751 \\
 & 2\,km & 1,980\,m / 13.8\,m & \textbf{0.349} & 0.429 (0.83) & 0.365 (3.04) & 1.100 \\
 & 4\,km & 3,980\,m / 13.0\,m & 0.450 & 0.471 (1.42) & \textbf{0.407} (4.04) & 0.921 \\
 & 6\,km & 5,980\,m / 13.1\,m & 0.655 & 0.481 (2.46) & \textbf{0.427} (5.33) & 0.798 \\
 & 8\,km & 7,980\,m / 13.5\,m & 1.037 & 0.603 (4.25) & \textbf{0.518} (6.88) & 0.866 \\
 & Native Full & 11,237\,m / 164.8\,m & 1.959 & 0.681 (5.46) & \textbf{0.677} (8.46) & 0.884 \\
\midrule
OMA & 0.2\,km & 195\,m / 9.6\,m & 0.248 & 0.398 (0.00) & 0.248 (0.00) & \textbf{0.245} \\
 & 0.5\,km & 495\,m / 17.6\,m & \textbf{0.250} & 0.416 (0.00) & \textbf{0.250} (0.02) & 0.251 \\
 & 1\,km & 995\,m / 17.3\,m & 0.310 & 0.437 (0.00) & 0.303 (1.30) & \textbf{0.299} \\
 & 2\,km & 1,980\,m / 15.5\,m & 0.347 & 0.407 (0.40) & \textbf{0.340} (2.65) & 0.352 \\
 & 4\,km & 3,980\,m / 23.9\,m & 0.537 & 0.486 (1.58) & 0.398 (3.98) & \textbf{0.395} \\
 & 6\,km & 5,980\,m / 65.7\,m & 0.908 & 0.511 (2.72) & \textbf{0.441} (5.30) & 0.450 \\
 & 8\,km & 7,980\,m / 80.6\,m & 1.553 & 0.581 (4.40) & 0.500 (6.98) & \textbf{0.499} \\
 & Native Full & 9,527\,m / 106.3\,m & 1.935 & 0.562 (4.37) & \textbf{0.480} (7.14) & 0.503 \\
\bottomrule
\end{tabular}\end{adjusttable}
\end{table}

\begin{table}[!htbp]
\centering
\caption{Four-tier nested RPC order diagnostic across expanded San Fernando LiDAR ($0.1$--$2$\,km, $40$ tiles, $31.78$\,km$^2$) and JAX/OMA ($2{,}525$ held-out tasks, $0$ failures; within-city scale-specific priors, cap100 RMSE in px; \textbf{bold} marks lowest among the four tiers). Rightmost column gives selection rates for affine-8 / 1st / 2nd / layered 3rd (\texttt{a/1/2/3}); four-feature OC-Select differs from span-only by ${<}0.006$\,px in every row.}
\label{tab:app_multiscale_order}
\scriptsize
\setlength{\tabcolsep}{3.4pt}
\begin{adjusttable}\begin{tabular}{llrrrrrrrr}
\toprule
City & Scale & Win./Dt & Affine-8 & 1st $\ell_1$ & 2nd $\ell_1$ & Layered $\ell_1$ & OC-Select & Span-Only & Sel.\ \% (a/1/2/3) \\
\midrule
San Fernando & 0.1\,km & 200 / 38 & 0.262 & \textbf{0.256} & \textbf{0.256} & 0.408 & 0.262 & 0.262 & 100 / 0 / 0 / 0 \\
(LiDAR) & 0.2\,km & 200 / 38 & 0.270 & \textbf{0.268} & \textbf{0.268} & 0.428 & 0.270 & 0.270 & 100 / 0 / 0 / 0 \\
 & 0.5\,km & 200 / 38 & \textbf{0.273} & \textbf{0.273} & \textbf{0.273} & 0.447 & 0.273 & 0.273 & 100 / 0 / 0 / 0 \\
 & 1\,km & 200 / 38 & 0.318 & \textbf{0.310} & 0.312 & 0.432 & 0.314 & 0.313 & 70 / 30 / 0 / 0 \\
 & 2\,km & 50 / 38 & 0.673 & 0.357 & \textbf{0.346} & 0.390 & 0.357 & 0.357 & 0 / 100 / 0 / 0 \\
\midrule
JAX & 0.2\,km & 192 / 20 & 0.281 & \textbf{0.275} & \textbf{0.275} & 0.445 & 0.281 & 0.281 & 98 / 0 / 2 / 0 \\
 & 0.5\,km & 192 / 20 & 0.274 & \textbf{0.272} & \textbf{0.272} & 0.418 & 0.274 & 0.274 & 92 / 5 / 4 / 0 \\
 & 1\,km & 192 / 20 & 0.324 & \textbf{0.316} & 0.320 & 0.437 & 0.321 & 0.316 & 15 / 78 / 8 / 0 \\
 & Full & 24 / 20 & 14.317 & 1.959 & 0.933 & \textbf{0.681} & 0.682 & 0.681 & 0 / 0 / 2 / 98 \\
\midrule
OMA & 0.2\,km & 344 / 43 & 0.272 & \textbf{0.269} & \textbf{0.269} & 0.432 & 0.272 & 0.272 & 98 / 2 / 0 / 0 \\
 & 0.5\,km & 344 / 43 & \textbf{0.276} & \textbf{0.276} & \textbf{0.276} & 0.433 & 0.277 & 0.276 & 94 / 5 / 1 / 0 \\
 & 1\,km & 344 / 43 & 0.313 & \textbf{0.305} & 0.309 & 0.409 & 0.307 & 0.305 & 34 / 58 / 8 / 0 \\
 & Full & 43 / 43 & 11.783 & 1.935 & 0.614 & \textbf{0.562} & 0.608 & 0.614 & 0 / 0 / 53 / 47 \\
\bottomrule
\end{tabular}\end{adjusttable}
\end{table}

\clearpage
\begin{table}[!t]
\centering
\caption{Per-scale zero-shot deployment without target scale labels of frozen JAX and OMA selectors and single Eq.~\eqref{eq:monomial_cov}-rescaled ${\sim}10$\,km priors onto San Fernando LiDAR ($0.1$--$2$\,km, $850$ windows, $38$ dates, $1{,}700$ tasks, $0$ failures; cap100 RMSE in px; \textbf{bold} marks lowest displayed RMSE). \emph{All} rows average windows within scale and date, equally across scales within date, then across dates; \% 1st counts windows.}
\label{tab:app_sf_zeroshot}
\scriptsize
\setlength{\tabcolsep}{3.0pt}
\begin{adjusttable}\begin{tabular}{llrrrrrrrr}
\toprule
Direction & Scale (Win.) & \% 1st & OC-Select & Affine-8 & Resc.\ 1st & Resc.\ 2nd & Resc.\ Lay. & Resc.\ Off.\ $\ell_1$ & Sel $-$ Lay.\ (95\% CI) \\
\midrule
JAX $\to$ SF & 0.1\,km (200) & 100.0\% & \textbf{0.262} & \textbf{0.262} & \textbf{0.262} & \textbf{0.262} & 0.408 & \textbf{0.262} & $-$0.145 [$-$0.160, $-$0.131] \\
 & 0.2\,km (200) & 99.5\% & 0.270 & 0.270 & 0.270 & 0.270 & 0.428 & \textbf{0.269} & $-$0.159 [$-$0.180, $-$0.138] \\
 & 0.5\,km (200) & 97.5\% & 0.284 & \textbf{0.273} & 0.280 & 0.280 & 0.447 & 0.281 & $-$0.163 [$-$0.189, $-$0.141] \\
 & 1\,km (200) & 95.5\% & 0.309 & 0.318 & \textbf{0.308} & 0.310 & 0.433 & 0.310 & $-$0.124 [$-$0.144, $-$0.105] \\
 & 2\,km (50) & 96.0\% & 0.356 & 0.673 & 0.353 & \textbf{0.345} & 0.391 & \textbf{0.345} & $-$0.036 [$-$0.058, $-$0.013] \\
 & All (850) & 98.0\% & 0.296 & 0.359 & 0.295 & \textbf{0.293} & 0.421 & \textbf{0.293} & $-$0.125 [$-$0.134, $-$0.117] \\
\midrule
OMA $\to$ SF & 0.1\,km (200) & 100.0\% & \textbf{0.256} & 0.262 & \textbf{0.256} & \textbf{0.256} & 0.408 & \textbf{0.256} & $-$0.152 [$-$0.167, $-$0.137] \\
 & 0.2\,km (200) & 100.0\% & \textbf{0.268} & 0.270 & \textbf{0.268} & \textbf{0.268} & 0.428 & \textbf{0.268} & $-$0.160 [$-$0.182, $-$0.140] \\
 & 0.5\,km (200) & 100.0\% & 0.279 & \textbf{0.273} & 0.279 & 0.279 & 0.447 & 0.280 & $-$0.168 [$-$0.193, $-$0.146] \\
 & 1\,km (200) & 99.0\% & 0.311 & 0.318 & \textbf{0.309} & 0.311 & 0.433 & 0.311 & $-$0.122 [$-$0.145, $-$0.101] \\
 & 2\,km (50) & 92.0\% & 0.350 & 0.673 & 0.351 & 0.344 & 0.392 & \textbf{0.342} & $-$0.042 [$-$0.062, $-$0.023] \\
 & All (850) & 99.3\% & 0.293 & 0.359 & 0.293 & 0.292 & 0.421 & \textbf{0.291} & $-$0.129 [$-$0.137, $-$0.120] \\
\bottomrule
\end{tabular}\end{adjusttable}
\end{table}

\section{Proofs and Scope of the Three Results}
\label{app:parsimony}

\paragraph{Theorem~\ref{thm:allocation}.}
Let $L_0,L_1$ denote the realized query losses of two fitted candidates. Because assignment uses $X$ and independent randomization only, $R_a=\mathbb E[L_0]-\mathbb E[a(X)g(X)]$ and $R_{\rm independent}=\mathbb E[L_0]-p\,\mathbb E[g(X)]$; subtracting yields the covariance identity. If dimensions are $k_0<k_1$, both rules average $k_0+p(k_1-k_0)$ parameters. Choose $t$ with $\Pr(g>t)\le p\le\Pr(g\ge t)$ and let $a_*$ equal $1$ above $t$, $0$ below, and a constant on ties giving mean $p$. For any rule $a$ with $\mathbb E a=p$, $R_a-R_{a_*}=\mathbb E[(a_*-a)(g-t)]\ge0$ with nonnegative integrand; for $a\equiv p$ it is strictly positive wherever $g\ne t$, whereas constant $g$ gives zero gain for all rules. This is a population identity; mis-estimating $g$ under shift can reverse the gain.

\paragraph{More than two orders.}
For candidate losses $L_k$ with conditional means $\ell_k(X)=\mathbb E[L_k\mid X]$ and selection probabilities $a_k(X)$, independent assignment with probabilities $\mathbb E[a_k]$ preserves the full order-frequency distribution and incurs excess risk $-\sum_k\operatorname{Cov}(a_k,\ell_k)$. Matching mean dimension alone need not match order frequencies; equal-budget BIC matches mean dimension, whereas the layout intervention permutes decisions within blocks.

\paragraph{Theorem~\ref{thm:benefit}.}
With $c=\alpha+C\delta$, support and query means become $Bc+U\delta$ and $B_Qc+G\delta$. Since $B^\top U=0$, both fits estimate $c$ by $B^\dagger y$ while the larger fit estimates $\delta$ by $U^\dagger y$ with uncorrelated spherical-noise errors. The variance of $B_Q\hat c$ cancels; the smaller fit incurs squared bias $\|G\delta\|^2/|\mathcal Q|$ and the larger fit adds variance $\sigma^2\operatorname{tr}(T(U^\top U)^{-1})$. For one column with $T>0$, canceling $T$ gives $|\delta|\,\|u\|_2>\sigma$ ($u=0$ is unidentified). Losses here are unclipped per-query squared Euclidean errors.

\paragraph{Local perspective scaling and support improvement.}
At $h=0$, differentiating $(Ax+b)/(1+h^\top x)$ in $h_j$ yields $-(Ax+b)x_j$. Projecting out affine terms on $x_i=x_0+\rho w_i$ ($\rho>0$, fixed $w_i$) leaves only the residual of $-\rho^2(Aw_i)w_{ij}$, so residualized columns scale as $\rho^2$ and $(U^\top U)^{-1}$ as $\rho^{-4}$ when nonsingular (not a global power law for nonlinear RMSE, and RPC scans also vary query span). Meanwhile, the support RSS drop $\|P_Uy\|^2$ ($P_U=UU^\dagger$) has expectation $\|U\delta\|^2+\sigma^2\operatorname{rank}(U)$, mixing signal with noise and weighting directions differently from $T$; our calibrated checks in Section~\ref{sec:method_oc_select} serve as empirical proxies.

\paragraph{Theorem~\ref{thm:transfer} and RPC coordinates.}
Writing $\theta=\mu+Sz$, requiring $(S')^{-1}(D\theta-\mu')=S^{-1}(\theta-\mu)$ for all $\theta$ forces $S'=DS$ and $\mu'=D\mu$, giving identical objective values at corresponding feasible points without convexity. In the unconstrained differentiable convex case with $b_0\in\arg\min_b\ell(b,\mu)$, zero lies in the offset subdifferential $S\nabla_\theta\ell(b_0,\mu)+\beta[-1,1]^{\dim z}$ at $z=0$ iff $\|S\nabla_\theta\ell(b_0,\mu)\|_\infty\le\beta$, which is invariant under $\nabla_{\theta'}\ell'=D^{-1}\nabla_\theta\ell$ and $S'=DS$ (active constraints add the normal cone; testing a sub-block requires solving remaining penalized coordinates first). Under fixed origins, substituting $(L',P',H')=(L/r_L,P/r_P,H/r_H)$ and output half-scale ratios multiplies monomial coefficients by Eq.~\eqref{eq:monomial_cov}; origin shifts mix monomial orders and lie outside diagonal equivalence.
\end{document}